\documentclass{article}
\usepackage{spconf,amsmath, amssymb, amsfonts, hyperref}
\hypersetup{hidelinks}
\usepackage{textcomp}
\usepackage{xcolor}
\usepackage{array}
\usepackage{booktabs}
\usepackage{multirow}
\usepackage{tabularx}
\usepackage{makecell}
\usepackage[table]{xcolor}
\usepackage[dvipsnames]{xcolor}
\usepackage{graphicx}
\usepackage{bm}
\usepackage{xspace}

\newcommand{\methodname}{\textsc{Heron}\xspace}
\newcommand{\modulename}{MMC\xspace}

\title{HERON: Electrocardiogram Reconstruction from \\Photoplethysmography with Multimodal Conditioning}
\name{Shuitsu Koyama,\quad Shuntaro Suzuki,\quad Shunya Nagashima}
\address{Neurogica Inc.}

\begin{document}
\ninept
\maketitle
\begin{abstract}
Photoplethysmography (PPG) is a leading non-invasive technique for continuous cardiovascular monitoring, and generative models have recently enabled the reconstruction of electrocardiogram (ECG) waveforms from it.
However, existing methods condition only on PPG, discarding the accelerometer and temperature channels that wearable devices record alongside it, although motion artifacts and temperature variation are important sources of PPG degradation.
We propose a modality-masked conditioning mechanism for flow-matching ECG reconstruction, which injects temporally aligned channels (PPG and acceleration) into the sequence stream and slowly varying channels (temperature) into the timestep embedding, with an availability mask so that a single model serves PPG together with any subset of the auxiliary channels.
We evaluate it on four real-world PPG datasets under a subject-disjoint protocol against six retrained prior methods.
The proposed method achieved a lower heart rate error than all six baselines on every dataset.
\end{abstract}

\section{Introduction}
\label{sec:intro}

Cardiovascular disease (CVD) remains a leading cause of mortality and morbidity worldwide, with hypertension being one of its major risk factors~\cite{Fuchs, WHO}.
However, hypertension often remains undiagnosed or unrecognized, highlighting the need for continuous cardiac monitoring to support early detection of CVD.
The electrocardiogram (ECG) is the clinical reference, since the timing and morphology of its QRS complexes carry beat-level information that a heart rate alone cannot provide.
Acquiring it, however, requires chest electrodes or active hand contact, whereas photoplethysmography (PPG), an optical measurement of blood volume changes in tissue, needs only a small non-invasive emitter and photodiode, so that it fits unobtrusively into a smartwatch or a ring and can run continuously for days, which is why it is the default sensing technique of consumer wearables~\cite{charlton, PPGreview}.
We address ECG reconstruction from wearable signals for all-day monitoring on devices with differing sensor sets: a single-lead ECG waveform is generated from noise conditioned on a PPG window and on the auxiliary channels the same device records, 3-axis acceleration and temperature, any of which may be unavailable~\cite{shome2024region, suzuki2026penguin, fang2025ppgflowecg}.

The task is difficult because PPG alone often does not determine beat timing: it is susceptible to motion artifacts, its quality depends on the measurement-site temperature, and motion in the cardiac band cannot be filtered out~\cite{Alfonso, Bent, WildPPG}.
A PPG-only generator may therefore introduce spurious beats or miss true beats under motion, reaching 13.4 bpm heart rate error on PPG-DaLiA in our experiments (Sec.~\ref{ssec:results}).
Generative reconstruction methods~\cite{aqajari2021end, shome2024region, nambu2025cardioflow, suzuki2026penguin, fang2025ppgflowecg} nevertheless condition on PPG alone, whereas heart rate estimators that exploit acceleration and temperature~\cite{PPG-DaLiA, WildPPG} predict a scalar at multi-second intervals and require every channel to be present at training and test time.

We propose \methodname, which extends the recent PPG-to-ECG reconstruction model PENGUIN~\cite{suzuki2026penguin} with a modality-masked conditioning (\modulename) mechanism.
Rather than concatenating the auxiliary channels with PPG, \modulename routes each by its time scale to the matching conditioning path and makes it optional with an availability bit, so that a missing channel contributes exactly zero.

Our contributions are as follows:
\begin{itemize}
\setlength{\itemsep}{0pt}
\setlength{\parskip}{0pt}
\item We propose \modulename, which sends the per-sample channels to the sequence stream of a flow-matching generator and the slowly varying ones to its FiLM modulation, so that one checkpoint serves PPG with any auxiliary subset.
\item We retrain six prior methods on four datasets under one subject-disjoint split and score them with the same 8-second heart rate error.
\item We show gains over every retrained baseline, dataset-\hspace{0pt}dependent effects of the auxiliary modalities, degradation when either injection path is misrouted, and one checkpoint that runs when a channel is withdrawn.
\end{itemize}

\section{Related Work}

\begin{figure*}[t]
    \centering
    \includegraphics[width=\linewidth]{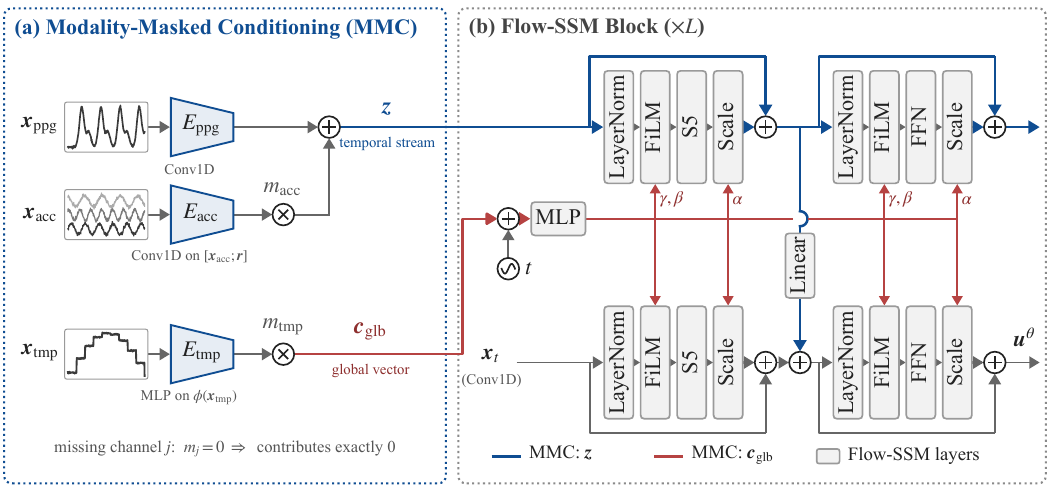}
    \caption{
    Framework of \textbf{\methodname}.
    (a) Modality-masked conditioning (\modulename): PPG and acceleration are encoded by one-dimensional convolutions and summed into the temporal stream $\bm{z}$, whereas temperature is reduced to its window statistics $\phi$ and embedded by a multilayer perceptron into the global vector $\bm{c}_{\mathrm{glb}}$; each auxiliary channel is gated by its availability bit $m_j$ (Eq.~\ref{eq:mmc}), so that a missing channel contributes exactly zero.
    (b) Flow-SSM block~\cite{suzuki2026penguin}, repeated $L$ times: $\bm{z}$ enters its conditioning stream by per-sample addition, and $\tau(t)+\bm{c}_{\mathrm{glb}}$ drives the scale, shift and gate ($\gamma,\beta,\alpha$) of every FiLM and Scale layer.
    }
    \label{fig:model_arch}
\end{figure*}

PPG-based cardiovascular monitoring has evolved from estimating scalar physiological measures to reconstructing continuous physiological waveforms.
Early waveform reconstruction methods used signal-domain mappings, including DCT-based PPG-to-ECG reconstruction~\cite{zhu2021learning}, while subsequent studies adopted generative approaches, such as adversarial learning for respiratory waveform reconstruction~\cite{aqajari2021end} and diffusion models for ECG and respiratory waveform generation~\cite{shome2024region, miao2025respdiff}.
More recently, flow-based methods have enabled efficient PPG-to-ECG generation: CardioFlow~\cite{nambu2025cardioflow} applies rectified flow directly in the waveform space, PPGFlowECG~\cite{fang2025ppgflowecg} performs rectified flow in a cross-modally aligned latent space, and PENGUIN~\cite{suzuki2026penguin} combines flow matching with state space models to reconstruct multiple vital-sign waveforms from PPG.
All of these methods condition on PPG alone, as do PPG foundation models~\cite{PaPaGei}.

Since motion artifacts dominate wearable PPG error, heart rate estimators exploit acceleration spectrally~\cite{TROIKA, Temko} or as an extra network input~\cite{PPG-DaLiA, BeliefPPG, Kechris}, and WildPPG~\cite{WildPPG} showed that the measurement-site temperature also affects PPG quality, proposing Temp-ResNet.
These methods predict scalars, assume all channels present, and do not reconstruct waveforms.

\section{Proposed Method}
\begin{table*}[t]
\setlength{\tabcolsep}{8.21pt}
\centering
    \caption{Quantitative comparison across four PPG datasets. HR is the mean absolute error of the heart rate over 8-second segments in bpm, and F1 is that of the R-peaks matched to the reference within a 50\,ms tolerance. \textbf{Bold} and \underline{underlined} values denote the best and second-best performance, respectively, and parentheses indicate the change in HR error relative to the best baseline.}
    \label{tab:main}
    \renewcommand{\arraystretch}{1.25}
    \begin{tabular}{l cc cc cc cc}
    \toprule
    \multirow{2}{*}{Method}&
    \multicolumn{2}{c}{WildPPG~\cite{WildPPG}}&
    \multicolumn{2}{c}{PPG-DaLiA~\cite{PPG-DaLiA}}&
    \multicolumn{2}{c}{PTT-PPG~\cite{PTT-PPG}}&
    \multicolumn{2}{c}{Multi-site PPG~\cite{MultisitePPG}}\\
    \cmidrule(l{1mm}r{1mm}){2-3}
    \cmidrule(l{1mm}r{1mm}){4-5}
    \cmidrule(l{1mm}r{1mm}){6-7}
    \cmidrule(l{1mm}r{1mm}){8-9}
    & HR~$\downarrow$& F1~$\uparrow$& HR~$\downarrow$& F1~$\uparrow$& HR~$\downarrow$& F1~$\uparrow$& HR~$\downarrow$& F1~$\uparrow$\\
    \hline
    CycleGAN~\cite{aqajari2021end}& 29.05& 0.230& 23.86& \underline{0.176}& 8.15& 0.051& 15.41& \underline{0.170}\\
    RDDM~\cite{shome2024region}& 23.96& 0.129& 18.68& 0.125& 15.78& 0.144& 13.76& 0.146\\
    RespDiff~\cite{miao2025respdiff}& 19.18& 0.235& 36.58& 0.168& 29.22& 0.175& 17.36& 0.127\\
    PaPaGei-S~\cite{PaPaGei}& 52.47& 0.162& 48.30& \textbf{0.179}& 45.38& 0.180& 48.57& \textbf{0.183}\\
    PPGFlowECG~\cite{fang2025ppgflowecg}& 21.90& 0.127& 20.27& 0.139& 14.95& 0.149& 28.03& 0.149\\
    PENGUIN~\cite{suzuki2026penguin}& \underline{10.66}& \underline{0.344}& \underline{17.43}& 0.136& \underline{4.53}& \textbf{0.695}& \underline{10.47}& 0.146\\
    \hline
    \rowcolor{blue!8}
    \textbf{Ours}& \textbf{8.30}~({\color{ForestGreen}-2.36})& \textbf{0.419}& \textbf{10.07}~({\color{ForestGreen}-7.36})& 0.153& \textbf{4.34}~({\color{ForestGreen}-0.19})& \underline{0.681}& \textbf{9.22}~({\color{ForestGreen}-1.25})& 0.144\\
    \bottomrule
    \end{tabular}
\end{table*}

We propose \methodname, a flow-matching model that generates an ECG waveform from noise conditioned on PPG and on any available subset of auxiliary channels, with two modules (Fig.~\ref{fig:model_arch}): \modulename, which encodes the channels into a temporal stream and a global vector, each gated by an availability bit, and the Flow-SSM backbone~\cite{suzuki2026penguin}.

\subsection{Problem Statement}

For each window we reconstruct a single-lead ECG $\hat{\bm{y}} \in \mathbb{R}^{1\times T}$ aligned with the inputs: a PPG window $\bm{x}_{\mathrm{ppg}} \in \mathbb{R}^{1\times T}$, 3-axis acceleration $\bm{x}_{\mathrm{acc}} \in \mathbb{R}^{3\times T}$, temperature $\bm{x}_{\mathrm{tmp}} \in \mathbb{R}^{1\times T}$, and an availability mask $\bm{m} = (m_{\mathrm{acc}}, m_{\mathrm{tmp}}) \in \{0,1\}^{2}$, where $T$ is the number of samples in a window and $m_j = 0$ marks channel $j$ as missing, its content replaced by zeros.
All channels are resampled to a common rate $f_s$; PPG-only reconstruction~\cite{shome2024region, suzuki2026penguin} is the case $\bm{m} = \bm{0}$, and training also uses the ground-truth ECG $\bm{y}$, a timestep $t \sim \mathcal{U}(0,1)$, and noise $\bm{x}_0 \sim \mathcal{N}(\bm{0}, \bm{I})$.

\subsection{Modality-Masked Conditioning}

Concatenating all channels into one input~\cite{PPG-DaLiA, WildPPG} prevents inference when a channel is missing and forces a slowly varying channel into a per-sample alignment it lacks.
\modulename instead produces two conditioning signals matching the channel time scales, a temporal stream $\bm{z} \in \mathbb{R}^{n\times T}$ and a global vector $\bm{c}_{\mathrm{glb}} \in \mathbb{R}^{n}$, where $n$ is the backbone embedding width.
The encoders $E_{\mathrm{ppg}}$ and $E_{\mathrm{acc}}$ are one-dimensional convolutional networks with kernel size $f_s/4$ that map $\bm{x}_{\mathrm{ppg}}$ and $[\bm{x}_{\mathrm{acc}}; \bm{r}]$ to $\bm{h}_{\mathrm{ppg}}, \bm{h}_{\mathrm{acc}} \in \mathbb{R}^{n\times T}$, where $r_k = \|\bm{x}_{\mathrm{acc}}[:,k]\|_2$ is the per-sample acceleration magnitude, appended as a fourth channel since motion intensity is orientation-independent.
Temperature is first reduced to the window statistics $\phi(\bm{x}_{\mathrm{tmp}}) = [\mu, \sigma, \min, \max, \text{slope}]$ and then embedded by a multilayer perceptron $E_{\mathrm{tmp}}$, because it is sampled far more slowly than PPG (0.5 Hz on WildPPG~\cite{WildPPG}) and carries no per-sample detail at $f_s$.

The two streams are gated by the availability bits,
\begin{align}
    \label{eq:mmc}
    \bm{z} = \bm{h}_{\mathrm{ppg}} + m_{\mathrm{acc}}\, \bm{h}_{\mathrm{acc}}, \quad
    \bm{c}_{\mathrm{glb}} = m_{\mathrm{tmp}}\, E_{\mathrm{tmp}}(\phi(\bm{x}_{\mathrm{tmp}})) ,
\end{align}
where $\bm{z}$ enters the conditioning stream of every Flow-SSM block by the per-sample addition of~\cite{suzuki2026penguin}, and $\bm{c}_{\mathrm{glb}}$ is added to the sinusoidal timestep embedding $\tau(t)$, so that the sum $\tau(t)+\bm{c}_{\mathrm{glb}}$ drives the scale, shift and gate of the existing adaptive LayerNorm~\cite{FiLM, DiT} in every block and in the final layer.
A missing modality contributes exactly zero, so one checkpoint serves any auxiliary subset without retraining, and a further slowly varying channel joins $\bm{c}_{\mathrm{glb}}$ with its own bit.
Since Eq.~\ref{eq:mmc} only changes what enters the two paths, \modulename applies to any conditional generator with a sequence-level and a global path~\cite{shome2024region, fang2025ppgflowecg, DiT}.

\subsection{Flow Matching Formulation}

The generator is an optimal-transport conditional flow matching model~\cite{OT-CFM}, a continuous normalizing flow~\cite{NeuralODE} that carries a Gaussian prior $\bm{x}_0\sim\mathcal{N}(\bm{0},\bm{I})$ onto the distribution of ECG windows under the conditioning produced by \modulename.
Regressing a network on the velocity field of the probability path is intractable, but conditioning that field on a single data sample yields an objective with the same gradient~\cite{OT-CFM}; with the straight-line path $\bm{x}_t=(1-t)\bm{x}_0+t\,\bm{y}$ its velocity is the constant displacement $\bm{y}-\bm{x}_0$, so that the training objective is
\begin{align}
    \label{eq:loss}
    \mathcal{L}(\theta) = \mathbb{E}_{t, \bm{x}_0, \bm{y}}\big\|\bm{u}^\theta(\bm{x}_t, t, \bm{z}, \bm{c}_{\mathrm{glb}}) - (\bm{y} - \bm{x}_0)\big\|^2 ,
\end{align}
with $t\sim\mathcal{U}[0,1]$ and no further weighting.
At inference we draw $\bm{x}(0)=\bm{x}_0$ and integrate $d\bm{x}/dt = \bm{u}^\theta$ up to $t=1$ with Heun's method~\cite{ODE} in $n_{\mathrm{step}}$ uniform steps, taking $\hat{\bm{y}}=\bm{x}(1)$.

\section{Experiments}
\begin{figure*}[t]
  \centering
  \includegraphics[width=\linewidth]{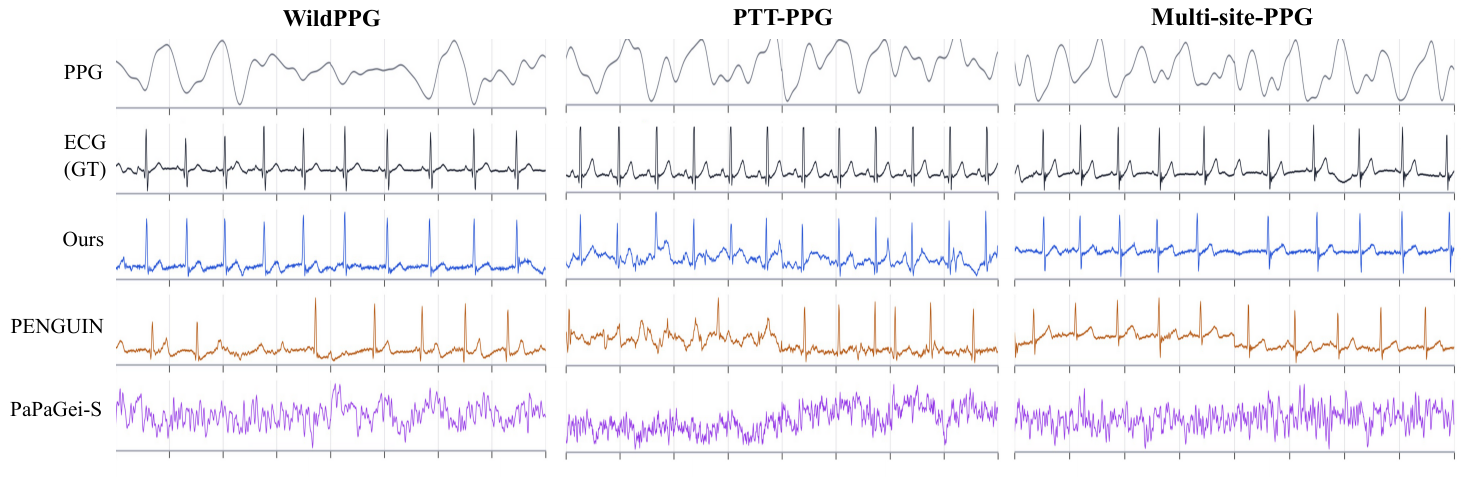}
  \caption{Qualitative comparison of the ECG reconstructed from PPG over an 8-second segment of one unseen subject on three of the datasets; the proposed method recovers the R-peak positions of the reference and preserves the QRS morphology.}
  \label{fig:qual_result}
\end{figure*}

\subsection{Datasets and Data Pre-processing}

We used four real-world datasets providing synchronized PPG, 3-axis acceleration, and reference ECG, three of which additionally provide temperature: WildPPG~\cite{WildPPG} (16 subjects, four sites, 13.5 h each, outdoors); the wrist-worn PPG-DaLiA~\cite{PPG-DaLiA} (15 subjects, eight daily activities), with which it forms the standard ECG reconstruction benchmark~\cite{suzuki2026penguin}; the finger-clip PTT-PPG~\cite{PTT-PPG} (22 subjects, sitting/walking/running); and Multi-site PPG~\cite{MultisitePPG}, an in-the-wild set from an earring, ring, watch and necklace.

Following~\cite{suzuki2026penguin, shome2024region}, all channels were resampled to 128 Hz, ECG high-pass filtered at 0.5 Hz, PPG band-pass filtered between 0.5 and 4 Hz, and acceleration high-pass filtered at 0.3 Hz; windows were non-overlapping and 4 s long ($T=512$), PPG and ECG z-scored per window and scaled to $[-1,1]$, acceleration and temperature standardized with training-set statistics.
On WildPPG the green PPG and the co-located auxiliary channels of the four sites were pooled and paired with the sternum ECG~\cite{suzuki2026penguin}, on PPG-DaLiA the wrist channels of the Empatica E4, and on PTT-PPG the infrared distal PPG with the IMU and first temperature channel.
Following the 6:1:1 ratio of~\cite{suzuki2026penguin}, subjects were shuffled with a fixed seed and $\lfloor S/8 \rfloor$ of the $S$ assigned to each of validation and test, giving 12 / 2 / 2 on WildPPG, 13 / 1 / 1 on PPG-DaLiA, 18 / 2 / 2 on PTT-PPG and 16 / 2 / 2 on Multi-site PPG; neither set entered the standardization statistics.

\subsection{Evaluation Metrics}
\label{ssec:metric}

We report the heart rate error, the standard metric since RDDM~\cite{shome2024region}: R-peaks were detected on the reconstructed and ground-truth ECG with the Hamilton method~\cite{Hamilton} over 8-second segments, and the mean absolute error in bpm taken over all test segments with one scorer, so failing on hard segments is not rewarded.
It requires well-formed QRS complexes and reflects beat timing rather than full morphology.
We further report the F1 of the reconstructed R-peaks matched to the reference within a 50\,ms tolerance.

\subsection{Baselines}

The six prior methods retrained under our split cover GAN, diffusion, flow, and foundation models: CycleGAN~\cite{aqajari2021end}, RDDM~\cite{shome2024region}, RespDiff~\cite{miao2025respdiff}, PaPaGei-S~\cite{PaPaGei}, PENGUIN~\cite{suzuki2026penguin} and the latent rectified flow PPGFlowECG~\cite{fang2025ppgflowecg}.
PENGUIN, whose backbone our model shares, is its closest baseline.

\subsection{Implementation Details}

\methodname was trained with AdamW~\cite{adamw} at learning rate $1.0\times10^{-3}$, batch size 64, up to 300 epochs, early-stopped after 10 epochs without improvement, with the backbone hyperparameters of~\cite{suzuki2026penguin} ($L=4$, $n=128$, latent state 256) and 25 Heun steps; the six prior methods were run from their public code with their own defaults, only the split changed.
Every model was trained with all of its channels present; the availability bits were cleared only at inference.
The model has 5.14 M parameters and 45.7 ms inference per window. The four WildPPG sites were pooled within each split, which acts as augmentation.

\setlength{\tabcolsep}{2.73pt}
\begin{table}[t]
\centering
    \small
    \caption{Ablation of the auxiliary modalities, one model retrained per configuration, in HR error~[bpm]. Multi-site PPG has no temperature channel, so (iii) coincides with (iv) and (ii) with (i). \textbf{Bold} indicates the best performance.}
    \label{tab:ablation}
    \renewcommand{\arraystretch}{0.9}
    \begin{tabular}{c l c c c c}
        \toprule
        \multicolumn{2}{l}{\textbf{Model}}& WildPPG& DaLiA& PTT& Multi\\
        \hline
        (i) & Without auxiliary modalities& 9.07& 13.43& 8.91& 9.81\\
        (ii) & Without acceleration& 9.35& 10.30& 6.63& --\\
        (iii) & Without temperature& \textbf{7.48}& 15.12& \textbf{4.20}& --\\
        \rowcolor{blue!8}
        (iv) & Ours (PPG+ACC+Temp)& 8.30& \textbf{10.07}& 4.34& \textbf{9.22}\\
        \bottomrule
    \end{tabular}
\end{table}

\setlength{\tabcolsep}{4.73pt}
\begin{table}[t]
\centering
    \small
    \caption{Ablation of the injection paths, with the auxiliary channels held fixed, in HR error~[bpm].}
    \label{tab:injection}
    \renewcommand{\arraystretch}{0.9}
    \begin{tabular}{l c c}
        \toprule
        \textbf{Injection path}& PPG-DaLiA& PTT-PPG\\
        \hline
        All channels concatenated at the input& 16.39& 7.97\\
        Temperature $\rightarrow$ temporal stream& 12.42& 8.98\\
        Acceleration $\rightarrow$ global vector& 12.13& 7.90\\
        \rowcolor{blue!8}
        Ours, as proposed& \textbf{10.07}& \textbf{4.34}\\
        \bottomrule
    \end{tabular}
\end{table}

\setlength{\tabcolsep}{11.07pt}
\begin{table}[t]
\centering
    \small
    \caption{Channels removed at inference from the model of Table~\ref{tab:main} by clearing its availability bits, in HR error~[bpm]. The first row is a separate network trained on PPG alone. \textbf{Bold} and \underline{underlined}: best and second best.}
    \label{tab:missing}
    \renewcommand{\arraystretch}{0.9}
    \begin{tabular}{l c c}
        \toprule
        \textbf{Channels at inference}& PPG-DaLiA& PTT-PPG\\
        \hline
        Model trained on PPG only& 13.43& 8.91\\
        \hline
        PPG only& 12.85& \textbf{3.75}\\
        $-$ACC& 12.25& 4.14\\
        $-$Temp& \underline{10.91}& \underline{3.80}\\
        \rowcolor{blue!8}
        All& \textbf{10.07}& 4.34\\
        \bottomrule
    \end{tabular}
\end{table}

\subsection{Results and Discussion}
\label{ssec:results}

\noindent\textbf{Comparison with prior methods.}\;
Table~\ref{tab:main} shows the heart rate error and R-peak F1 of every method on the four datasets.
The proposed method achieved HR errors of 8.30, 10.07, 4.34, and 9.22 bpm on WildPPG, PPG-DaLiA, PTT-PPG, and Multi-site PPG, respectively, outperforming the closest baseline, PENGUIN, by 2.36, 7.36, 0.19, and 1.25 bpm, respectively.
The margin was largest on PPG-DaLiA, while it was smallest on PTT-PPG, where PENGUIN was itself strong; all results use one seed and split.

\noindent\textbf{R-peak detection.}\;
R-peak F1 was more mixed. Our model achieved the highest F1 of 0.419 on WildPPG, outperforming PENGUIN by 0.075 points, and an F1 of 0.681 on PTT-PPG, comparable to the 0.695 of PENGUIN, while it was not the best on the other two datasets.
On PPG-DaLiA and Multi-site PPG every F1 fell between 0.13 and 0.18, the highest being PaPaGei-S, whose recall was 1.7 to 1.8 times its precision while its HR error was the worst of all, so that value reflects over-generation.

\noindent\textbf{Qualitative results.}\;
Fig.~\ref{fig:qual_result} shows reconstructions of an 8-second segment for one unseen subject of WildPPG, PTT-PPG and Multi-site PPG: on all three our model follows the reference morphology and keeps the QRS complexes sharp, whereas PENGUIN produces noisier and lower-amplitude beats, and PaPaGei-S produces no recognizable QRS complexes.

\noindent\textbf{Auxiliary modalities.}\;
Table~\ref{tab:ablation} shows the model retrained once per auxiliary subset.
On WildPPG and PTT-PPG removing temperature (iii) improved the HR error relative to using it (iv), so acceleration accounted for the gain and temperature hurt, whereas on PPG-DaLiA (iii) performed worse than the PPG-only model (i), so acceleration was harmful alone yet beneficial with temperature.

\noindent\textbf{Injection paths.}\;
Table~\ref{tab:injection} shows what changes when only the injection path is altered: misrouting a channel increased the HR error by 2.1 to 4.6 bpm, and input concatenation yielded an HR error of 16.39 bpm on PPG-DaLiA, which was higher than the 13.43 bpm of even the PPG-only model.
The path also governs the penalty of an uninformative modality: on PTT-PPG, injecting temperature into the global vector increased the HR error by only 0.14 bpm over dropping it (4.34 and 4.20 bpm, respectively), whereas injecting it into the temporal stream increased the error to 8.98 bpm.

\noindent\textbf{Missing channels at inference.}\;
Table~\ref{tab:missing} shows the same model with its availability bits cleared at inference.
On PPG-DaLiA the error increased as channels were withdrawn, reaching 12.85 bpm with PPG alone, while on PTT-PPG it decreased to 3.75 bpm, consistent with the harmfulness of temperature there. PPG-only inference from the multimodally trained model achieved HR errors of 12.85 and 3.75 bpm on PPG-DaLiA and PTT-PPG, respectively, outperforming a separately trained PPG-only network, which achieved 13.43 and 8.91 bpm, respectively. A possible explanation is that the auxiliary modalities provide privileged context during training, helping optimize the shared backbone toward a more robust PPG-to-ECG mapping that partially survives masking the auxiliary inputs at inference.

\section{Conclusion}

In this study, we addressed ECG reconstruction from wearable PPG with the possibly missing auxiliary channels recorded by the same device.
We proposed \modulename, which routes PPG and acceleration to the temporal conditioning stream of a flow-matching ECG reconstructor and temperature to its FiLM modulation, gating each auxiliary channel with an availability bit.
Against six retrained prior methods, \methodname achieved the lowest HR error on all four datasets, reducing that of the closest baseline by up to 7.36\,bpm, and the injection path determined both the gain from an informative channel and the penalty of an uninformative one.
A single checkpoint ran with any auxiliary subset, and its PPG-only inference outperformed a separately trained PPG-only network.
Future work includes multi-seed evaluation and further slowly varying channels.

\ninept
\vfill\pagebreak
\bibliographystyle{IEEEbib}
\bibliography{refs}

\end{document}